\documentclass[letterpaper]{article} 
\usepackage{aaai2027}  
\usepackage[hyphens]{url}  
\usepackage{graphicx} 
\usepackage{natbib}  
\usepackage{caption} 
\usepackage{algorithm}
\usepackage{algorithmic}

\usepackage{booktabs}

\usepackage{amsmath}
\usepackage{amssymb}

\newcommand{\uivgain}[1]{\,\mbox{\textbf{\ensuremath{\boldsymbol{\uparrow}}#1}}}
\newcommand{\uivdrop}[1]{\,\mbox{\textbf{\ensuremath{\boldsymbol{\downarrow}}#1}}}

\title{PACE: Progressive Arbitration of Clicks with Evidence for Training-Free GUI Grounding}
\author{
    Yi Zou\equalcontrib,
    Shun Zou\equalcontrib,
    Jinming Yao,
    Zhengyang Zhou,
    Xu Wang\corresponding
}
\affiliations{
    University of Science and Technology of China\\
    \{yizou, shunzou, yjm0905\}@mail.ustc.edu.cn, \{zzy0929, wx309\}@ustc.edu.cn
}

\begin{document}

\maketitle

\begin{abstract}
GUI grounding on professional desktop interfaces remains challenging because
actionable elements are often small and densely packed, while their visual
details are easily lost under a limited visual-token budget. Test-time zooming
can improve local resolution, but it may also exclude the target, discard
useful layout context, or amplify an initial localization error. We therefore
propose Progressive Arbitration of Clicks with Evidence (PACE), a training-free
framework for GUI grounding. PACE first uses Canvas Guideposts to highlight
instruction-relevant regions on the intact screenshot, and then applies
Winner-Stays Refinement to compare the current click with a new prediction from
a zoomed-in view before deciding whether to update it. Across twelve
general-purpose and GUI-specialized backbones ranging from 3B to 72B
parameters, PACE improves average grounding accuracy by 11.2 and 3.3
percentage points on ScreenSpot-Pro and UI-Vision, respectively. On the
challenging L3--L5 settings of WinDeskGround, PACE further achieves an average
gain of 4.6 points, demonstrating consistent benefits in increasingly complex
desktop environments with occlusion, visual interference, and multi-window
layouts across diverse applications and increasingly difficult visual
conditions.
\end{abstract}

\begin{links}
    \link{Code}{https://github.com/xiaolingdudu/PACE}
\end{links}

\section{Introduction}

GUI grounding locates an interactive position in an interface screenshot from a
natural-language instruction and is fundamental to visual GUI agents
~\citep{seeclick,uground}. Although large vision-language models have
substantially advanced this task, reliable grounding remains difficult on
professional desktop interfaces. Such interfaces are typically high
resolution and contain many small, densely arranged, and visually similar
controls. Under a limited visual-token budget, the fine-grained cues that
determine the click position can be compressed during image resizing and visual
encoding~\citep{monkey,llava_uhd,screenspot_pro,ui_vision}. Once weakened at the visual input,
these cues are difficult to recover through language reasoning alone.
Obtaining more informative visual observations at inference time has therefore
become an important direction for high-resolution GUI grounding.

Visual test-time scaling allocates additional visual computation at inference
time to increase the effective resolution of a target without updating model
parameters. Existing work has explored region search
~\citep{regionfocus,autofocus,drs_gui}, progressive zooming
~\citep{zoomclick,dimo_gui}, uncertainty control~\citep{ui_zoomer}, and
multi-view aggregation~\citep{mvp}. Despite their different mechanisms, these
methods primarily study how to generate, select, or aggregate useful visual
observations. In many progressive zooming pipelines, a new prediction is
immediately used as the center of the next crop or returned as the final
location, coupling the update of the visual observation with the update of the
prediction.

However, a higher-resolution local view does not necessarily yield a more
reliable location. Zooming can move the true target outside the viewport, cut
through a complete UI component, or remove the layout context needed to
distinguish similar controls. When subsequent crops are centered on an already
biased prediction, localization errors can also accumulate along the zoom
trajectory. Prior studies similarly observe that unconditional zooming can
reduce performance on some samples~\citep{zoomclick,ui_zoomer}. Producing a new
local prediction and accepting it are therefore distinct decisions. This
motivates us to formulate visual test-time scaling as two coupled questions:
where should the model look next, and does the new observation provide enough
evidence to update the current prediction?
This separation allows the model to acquire finer observations without
prematurely committing to every candidate location proposed along the zoom
trajectory.

We propose Progressive Arbitration of Clicks with Evidence (PACE), a
training-free framework for GUI grounding. PACE consists of two stages. Canvas
Guideposts (CG) first organizes UI elements into a small set of candidate
regions, selects those related to the instruction, and marks them on the intact
screenshot. The model thus obtains an initial click while retaining the global
layout and information outside the selected regions. Winner-Stays Refinement
(WSR) then acquires progressively finer local observations around the current
click. Each new click is treated as a candidate rather than an automatic
replacement. Using the same frozen vision-language model, PACE compares the
current and new clicks through a global overview and matched-scale local
evidence. The new click is accepted only when it receives stronger visual
support; otherwise, the current result is retained and the process stops.

We evaluate PACE on ScreenSpot-Pro and UI-Vision across twelve general-purpose
and GUI-specialized backbones ranging from 3B to 72B, obtaining average gains
of 11.2 and 3.3 percentage points, respectively. On WinDeskGround, PACE further
improves the challenging L3--L5 settings by 4.6 points on average. These gains
extend from dense professional interfaces to complex multi-window environments
with occlusion and visual interference.

Our contributions are summarized as follows:
\begin{itemize}
    \item We identify prediction updating as an underexplored problem in visual
    test-time scaling: a zoomed-in prediction should not automatically replace
    a plausible current click during iterative visual search.
    \item We introduce PACE, which first uses full-canvas spatial guideposts to steer the model toward promising regions, then treats each zoomed-in prediction as a challenger and updates the current click only when matched-scale evidence provides stronger visual support for the challenger.
    \item Across three complementary GUI grounding benchmarks, PACE improves
    ScreenSpot-Pro, UI-Vision, and WinDeskGround by 11.2, 3.3, and 4.6 points
    on average, with gains spanning model families, interface types, and
    increasingly complex desktop layouts.
\end{itemize}

\begin{figure}[t]
    \centering
    \includegraphics[width=\columnwidth]{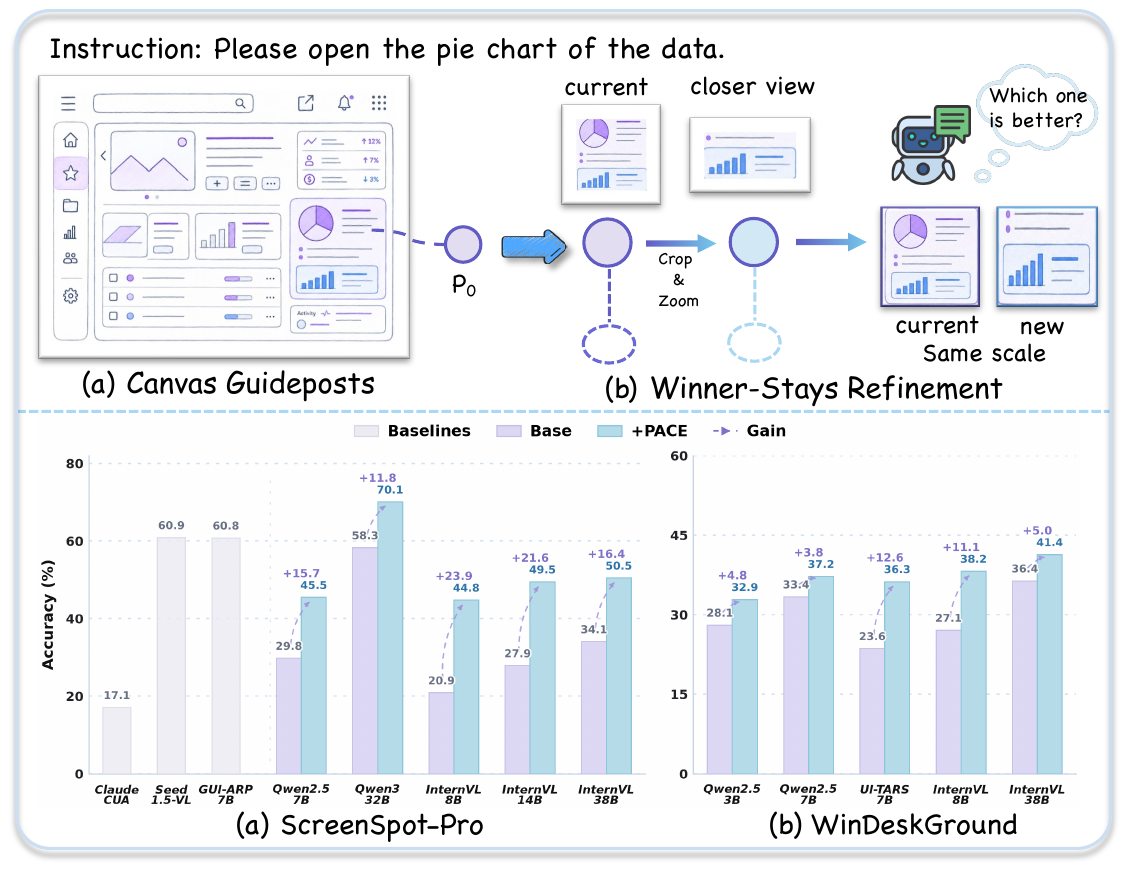}
    \caption{Motivation of PACE. Unlike automatic zoom-and-update,
    PACE compares matched-scale evidence and retains the better-supported click.}
    \label{fig:teaser}
\end{figure}

\section{Related Work}

\paragraph{GUI Grounding.}
GUI grounding maps language instructions to interactive locations and provides
the perceptual interface between visual understanding and GUI action. Early
screen-centric models improve the recognition of small interface elements
through high-resolution encoding and UI-specific supervision
~\citep{pix2struct,ureader,cogagent,screenai,ferret_ui}. Grounding-focused work improves
cross-platform localization through large-scale grounding
supervision~\citep{seeclick,uground,os_atlas}, while subsequent systems couple
grounding with end-to-end action prediction or specialized action
heads~\citep{showui,ui_tars,gui_actor,aguvis}. More recent approaches strengthen
spatial reasoning through reinforcement learning
~\citep{ui_r1,gui_g2,ui_venus,se_gui}.
Orthogonal to model training, Set-of-Mark and OmniParser expose interface
structure through visual annotations or screen parsing
~\citep{som,vip_llava,omniparser}.
Recent benchmarks further extend evaluation toward realistic computer-use
instructions across web, mobile, and desktop environments
~\citep{aitw,mind2web,webarena,visualwebarena,androidworld,osworld,osworld_g,windeskground}.
PACE uses such structure only to identify promising areas on the intact
screenshot; it neither updates the grounding model nor constrains the final
click to parsed elements.

\paragraph{Visual Test-Time Scaling for GUI Grounding.}
Visual test-time scaling allocates additional inference-time computation to
recover fine-grained evidence in high-resolution interfaces. Beyond GUI
grounding, guided visual search and dynamic focus improve perception of small
targets in crowded images~\citep{vstar,dyfo}. GUI-specific methods acquire
local observations through region search and iterative
zooming~\citep{regionfocus,zoomclick,dimo_gui,drs_gui,gta1}, choose observations
using predictive uncertainty~\citep{ui_zoomer,autofocus}, or aggregate
or select predictions across multiple views~\citep{mvp,bami}. These methods substantially
expand how a model searches for useful visual evidence. PACE studies the complementary question of how that evidence should change the current result: a prediction from a new local view is retained as a candidate and replaces the current click only after an explicit visual comparison between the new candidate and the current prediction.

\section{Method}

\begin{figure*}[t]
    \centering
    \includegraphics[width=\textwidth]{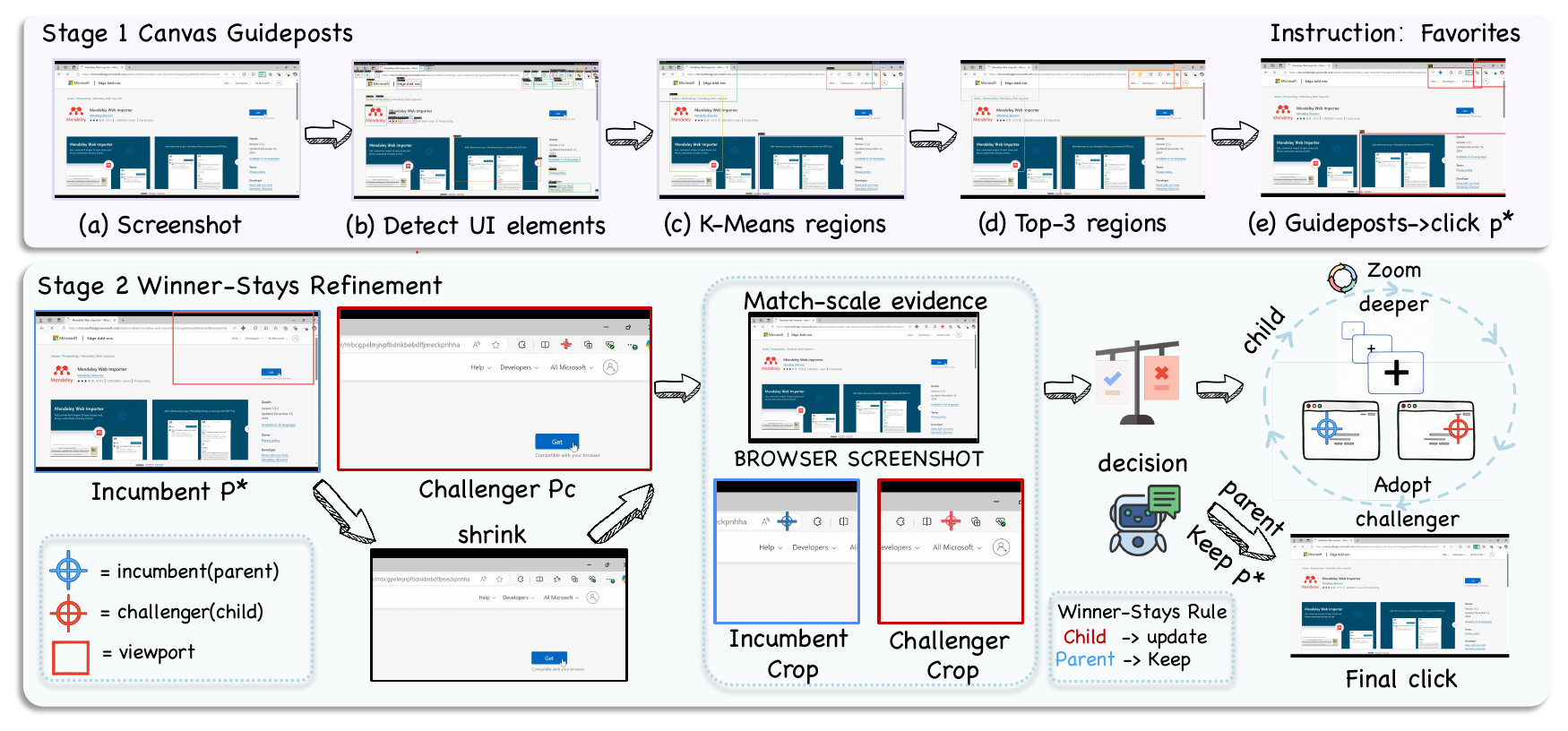}
    \caption{Overview of PACE. CG converts detected UI elements into
    instruction-relevant guideposts without imposing a hard crop. Starting from
    the resulting click, WSR repeatedly proposes a prediction from a closer
    view and accepts it only when matched-scale evidence favors the challenger;
    otherwise, the incumbent click is retained and the process stops.}
    \label{fig:framework}
\end{figure*}

As illustrated in Figure~\ref{fig:framework}, PACE is a two-stage,
training-free framework.
Given a GUI screenshot $I\in\mathbb{R}^{H\times W\times3}$ and an instruction
$T$, Canvas Guideposts (CG) marks instruction-relevant regions on the intact
screenshot and predicts an initial click $p_0$. Winner-Stays Refinement (WSR)
then obtains finer local observations around the current click and verifies
each new prediction before updating the result.

\subsection{Canvas Guideposts}

\paragraph{Candidate region construction.}
PACE first extracts a set of UI element boxes from the screenshot using
OmniParser V2:
\begin{equation}
\mathcal{E}=D(I)=\{e_i\}_{i=1}^{N_e},
\end{equation}
where $D$ denotes the UI element detector and each $e_i$ denotes a detected
element bounding box. To organize many scattered elements into a small number
of spatial regions, we represent each element by its normalized center, width,
height, and area:
\begin{equation}
f_i=[\,\lambda c_i^x,\lambda c_i^y,w_i,h_i,a_i\,].
\end{equation}
Here $\lambda$ increases the contribution of spatial location relative to
element geometry; we use $\lambda=4$ throughout. This representation groups
nearby controls while retaining coarse differences in element scale. We obtain
$K$ spatial clusters with the standard within-cluster objective:
\begin{equation}
\{\mu_j,z_i\}^{*}
=\arg\min_{\{\mu_j,z_i\}}
\sum_{i=1}^{N_e}\lVert f_i-\mu_{z_i}\rVert_2^2 ,
\end{equation}
where $z_i\in\{1,\ldots,K\}$ assigns element $e_i$ to a cluster. Each cluster
is converted into a candidate region by taking the padded union of its member
boxes:
\begin{equation}
R_j=\operatorname{Pad}\!\left(
\operatorname{BBox}\!\bigcup_{i:z_i=j}e_i\right),\qquad
\mathcal{R}=\{R_j\}_{j=1}^{K}.
\end{equation}
These regions summarize the spatial distribution of UI elements rather than
predicting a target category, and the final click is not required to lie inside
any region.

\paragraph{Initial localization on the full screenshot.}
Directly selecting region identifiers requires the model to follow an
additional output format. PACE instead reuses its native coordinate-grounding
ability. The model first produces a coarse coordinate prediction $q$ on the
clean screenshot, and the $K_g$ regions nearest to this point are selected:
\begin{equation}
q=M(I,T),\qquad
\mathcal{S}=\operatorname{TopK}_{R_j\in\mathcal{R}}
\big(-d(q,R_j),K_g\big),
\end{equation}
where $d(q,R_j)$ is the shortest distance from point $q$ to rectangle $R_j$ and
equals zero when $q$ lies inside the region. Expanding a single coarse point to
several nearby regions provides spatial tolerance for localization errors. We
then draw the boundaries of the selected regions on the original screenshot
and obtain the initial click:
\begin{equation}
I^g=\mathcal{G}(I,\mathcal{S}),\qquad p_0=M(I^g,T).
\end{equation}
The transformation $\mathcal{G}$ neither crops nor resizes the screenshot and
does not hide unselected areas. Thus $I^g$ preserves the original canvas and
coordinate system while highlighting a few regions that should be inspected
first. The guideposts are used only to produce $p_0$; subsequent zooming and
evidence comparison return to the clean screenshot $I$.

\subsection{Winner-Stays Refinement}

\paragraph{Local candidate generation.}
Starting from the full-screen viewport
$V_0=[0,W]\times[0,H]$ and the initial click $p_0$, PACE maintains a
maximum observation depth of $L$, including the full-screen view, and therefore
performs at most $L-1$ refinement rounds. At round $t$, $p_t$ denotes the
current click and $V_t$ the accepted viewport. If $V_t$ has width $w_t$ and
height $h_t$, the next candidate size is
\begin{equation}
\begin{aligned}
\widetilde w_{t+1}
&=\min\!\left(w_t,\max(\rho w_t,s_{\min})\right),\\
\widetilde h_{t+1}
&=\min\!\left(h_t,\max(\rho h_t,s_{\min})\right).
\end{aligned}
\end{equation}
PACE centers the candidate window on $p_t$ and clamps its position within
$V_t$ so that the requested crop size is preserved near viewport boundaries.
This produces a candidate child view and a new prediction expressed in the
full-image coordinate system:
\begin{equation}
\begin{aligned}
\widetilde V_{t+1}
&=\mathcal{Z}
(V_t,p_t;\widetilde w_{t+1},\widetilde h_{t+1}),\\
\widetilde p_{t+1}
&=\Phi_{\widetilde V_{t+1}}
\left(M\!\left(I[\widetilde V_{t+1}],T\right)\right),
\end{aligned}
\end{equation}
where $\rho$ is the shrink ratio, $s_{\min}$ prevents overly small crops, and
$\Phi_{\widetilde V_{t+1}}$ maps the local prediction back to the original
screenshot coordinates. Accepting the child produces a nested sequence of
observations, $V_0\supset V_1\supset\cdots$.

\paragraph{Evidence comparison and update.}
The local prediction $\widetilde p_{t+1}$ is treated as a challenger rather
than an automatic replacement for $p_t$. From the clean screenshot, PACE
constructs the ordered evidence bundle
\begin{equation}
\mathcal{B}_t=\left(
\mathcal{O}(I,p_t,\widetilde p_{t+1}),
\mathcal{C}_s(I,p_t),
\mathcal{C}_s(I,\widetilde p_{t+1})
\right),
\end{equation}
where $\mathcal{O}$ is a global overview showing both clicks and
$\mathcal{C}_s$ crops $s\times s$ original-image pixels around either click.
The two local crops therefore have identical visual scale. This prevents the
challenger from receiving an artificial advantage merely because it was
generated from a magnified viewport, while the overview preserves the global
interface layout. The comparison is intentionally asymmetric: crop depth alone
never justifies an update, and ambiguous evidence favors the current result.
Conversely, $\mathrm{same\_target}$ allows a better-centered challenger to be
accepted when both predictions refer to the same UI component.

Conditioned on the evidence views and instruction, the model returns
\begin{equation}
a_t=M(\mathcal{B}_t,T),\qquad a_t\in\mathcal{D}.
\end{equation}
The decision space is partitioned as
\begin{equation}
\begin{aligned}
\mathcal{D}_{\mathrm{up}}
&=\{\mathrm{child},\mathrm{same\_target}\},\\
\mathcal{D}_{\mathrm{keep}}
&=\{\mathrm{parent},\mathrm{undecidable}\}.
\end{aligned}
\end{equation}
If $a_t\in\mathcal{D}_{\mathrm{up}}$, PACE accepts the challenger and updates
the click and viewport:
\begin{equation}
(p_{t+1},V_{t+1})
=
(\widetilde p_{t+1},\widetilde V_{t+1}).
\end{equation}
If $a_t\in\mathcal{D}_{\mathrm{keep}}$, PACE retains $p_t$ and terminates.
Thus, the child viewport is accepted only when the challenger receives stronger
support, including the $\mathrm{same\_target}$ case in which it better
localizes the same UI component. The process also terminates when the viewport
cannot be reduced further or the maximum depth is reached. The final output is
the last retained click. In this way, zooming proposes increasingly detailed
candidates, but a prediction changes only after winning an explicit visual
comparison.

\begin{algorithm}[tb]
\caption{PACE: Progressive Arbitration of Clicks with Evidence}
\label{alg:pace}
\textbf{Input:} Screenshot $I$, instruction $T$, frozen VLM $M$,
UI detector $D$, region counts $K$ and $K_g$, maximum observation depth $L$,
shrink ratio $\rho$, minimum crop size $s_{\min}$, and evidence size $s$

\textbf{Output:} Final grounded coordinate $p^\star$
\begin{algorithmic}[1]
\STATE \textbf{Step 1: Canvas Guideposts.}
\STATE $\mathcal{E}\leftarrow D(I)$
\IF{$\mathcal{E}=\varnothing$}
    \STATE $p^\star\leftarrow M(I,T)$
\ELSE
    \STATE $\mathcal{R}\leftarrow
    \operatorname{SpatialCluster}(\mathcal{E},K)$
    \STATE $q\leftarrow M(I,T)$
    \STATE $\mathcal{S}\leftarrow
    \operatorname{NearestRegions}(q,\mathcal{R},K_g)$
    \STATE $I^g\leftarrow
    \operatorname{SoftOverlay}(I,\mathcal{S})$
    \STATE $p^\star\leftarrow M(I^g,T)$
\ENDIF

\STATE \textbf{Step 2: Winner-Stays Refinement.}
\STATE $V\leftarrow\operatorname{FullViewport}(I)$
\FOR{$\ell=1$ to $L-1$}
    \STATE $\widetilde V\leftarrow
    \operatorname{ShrinkViewport}(V,p^\star,\rho,s_{\min})$
    \IF{$\widetilde V=V$}
        \RETURN $p^\star$
    \ENDIF
    \STATE $\widetilde p\leftarrow
    \operatorname{ToGlobal}
    (M(I[\widetilde V],T),\widetilde V)$
    \STATE $\mathcal{B}\leftarrow
    \operatorname{MatchedEvidence}
    (I,p^\star,\widetilde p,s)$
    \STATE $a\leftarrow M(\mathcal{B},T)$
    \IF{$a\in
    \{\mathrm{child},\mathrm{same\_target}\}$}
        \STATE $(p^\star,V)\leftarrow
        (\widetilde p,\widetilde V)$
    \ELSE
        \RETURN $p^\star$
    \ENDIF
\ENDFOR
\RETURN $p^\star$
\end{algorithmic}
\end{algorithm}

\section{Experiments}

\begin{table*}[!t]
\centering
\small
\setlength{\tabcolsep}{1.2pt}
\begin{tabular*}{\textwidth}{@{\extracolsep{\fill}}lccccccccccccccc}
\toprule
\textbf{Agent Model}
& \multicolumn{2}{c}{\makebox[0pt][c]{\textbf{Development}}}
& \multicolumn{2}{c}{\makebox[0pt][c]{\textbf{Creative}}}
& \multicolumn{2}{c}{\makebox[0pt][c]{\textbf{CAD}}}
& \multicolumn{2}{c}{\makebox[0pt][c]{\textbf{Scientific}}}
& \multicolumn{2}{c}{\makebox[0pt][c]{\textbf{Office}}}
& \multicolumn{2}{c}{\makebox[0pt][c]{\textbf{OS}}}
& \multicolumn{3}{c}{\makebox[0pt][c]{\textbf{Avg}}} \\
\cmidrule(lr){2-3}\cmidrule(lr){4-5}\cmidrule(lr){6-7}\cmidrule(lr){8-9}\cmidrule(lr){10-11}\cmidrule(lr){12-13}\cmidrule(l){14-16}
& text & icon
& text & icon
& text & icon
& text & icon
& text & icon
& text & icon
& text & icon & avg \\
\midrule
\multicolumn{16}{c}{\textit{Proprietary methods}}\\
\cmidrule(lr){1-16}
GPT-4o & 1.3 & 0.0 & 1.0 & 0.0 & 2.0 & 0.0 & 2.1 & 0.0 & 1.1 & 0.0 & 0.0 & 0.0 & 1.3 & 0.0 & 0.8 \\
Claude (Computer Use) & 22.0 & 3.9 & 25.9 & 3.4 & 14.5 & 3.7 & 33.9 & 15.8 & 30.1 & 16.3 & 11.0 & 4.5 & 23.4 & 7.1 & 17.1 \\
GPT5-minimal (resized) & 22.1 & 2.1 & 28.8 & 4.2 & 17.3 & 4.7 & 41.7 & 10.0 & 27.7 & 7.5 & 22.4 & 9.0 & 26.4 & 5.8 & 18.5 \\
Seed-1.5-VL & 76.6 & 29.7 & 79.8 & 30.8 & 68.5 & 29.7 & 84.0 & 31.8 & 84.2 & 43.4 & 77.6 & 39.3 & 78.2 & 32.9 & 60.9 \\
\midrule
\multicolumn{16}{c}{\textit{Open-source methods}}\\
\cmidrule(lr){1-16}
OS-Atlas-7B & 33.1 & 1.4 & 28.8 & 2.8 & 12.2 & 4.7 & 37.5 & 7.3 & 33.9 & 5.7 & 27.1 & 4.5 & 28.1 & 4.0 & 18.9 \\
UGround-V1-2B & 50.0 & 3.4 & 42.9 & 4.2 & 17.3 & 6.2 & 50.0 & 13.6 & 45.8 & 13.2 & 28.0 & 5.6 & 38.8 & 7.0 & 26.6 \\
UGround-V1-7B & 51.9 & 2.8 & 47.5 & 9.8 & 18.8 & 1.6 & 57.6 & 14.5 & 60.5 & 13.2 & 38.3 & 7.9 & 45.2 & 8.1 & 31.1 \\
GUI-ARP-7B & 77.9 & 39.3 & 74.6 & 27.3 & 74.6 & 21.9 & 79.2 & 40.0 & 85.9 & 50.9 & 69.2 & 37.1 & 76.5 & 35.4 & 60.8 \\
\midrule
\multicolumn{16}{c}{\textit{Our method}}\\
\cmidrule(lr){1-16}
Qwen2.5-VL-3B & 43.5 & 9.0 & 42.9 & 5.6 & 30.5 & 9.4 & 56.9 & 20.0 & 59.9 & 18.9 & 31.8 & 10.1 & 44.4 & 11.3 & 31.8 \\
\quad +\,PACE & 61.0 & 21.4 & 46.0 & 11.9 & 24.4 & 15.6 & 50.0 & 11.8 & 71.2 & 30.2 & 61.7 & 24.7 & 50.9 & 18.0 & 38.3\uivgain{6.5} \\
Qwen2.5-VL-7B & 51.3 & 8.3 & 36.4 & 6.3 & 25.9 & 6.2 & 51.4 & 11.8 & 55.4 & 20.8 & 37.4 & 9.0 & 42.4 & 9.4 & 29.8 \\
\quad +\,PACE & 70.1 & 20.7 & 53.0 & 15.4 & 45.7 & 12.5 & 61.1 & 16.4 & 75.1 & 32.1 & 65.4 & 34.8 & 60.8 & 20.9 & 45.5\uivgain{15.7} \\
Qwen2.5-VL-72B & 77.3 & 24.1 & 72.2 & 23.8 & 61.4 & 20.3 & 79.2 & 33.6 & 81.9 & 45.3 & 74.8 & 39.3 & 73.9 & 29.5 & 56.9 \\
\quad +\,PACE & 86.4 & 29.0 & 77.3 & 34.3 & 67.0 & 28.1 & 80.6 & 32.7 & 87.6 & 47.2 & 78.5 & 41.6 & 79.1 & 34.3 & 62.0\uivgain{5.1} \\
Qwen3-VL-8B & 77.9 & 33.1 & 72.2 & 16.8 & 60.4 & 26.6 & 81.9 & 34.5 & 83.1 & 35.8 & 72.9 & 31.5 & 74.2 & 28.8 & 56.9 \\
\quad +\,PACE & 83.1 & 37.2 & 72.2 & 26.6 & 74.1 & 28.1 & 85.4 & 31.8 & 88.1 & 62.3 & 77.6 & 46.1 & 79.7 & 36.3 & 63.1\uivgain{6.2} \\
Qwen3-VL-32B & 76.6 & 20.7 & 76.8 & 28.7 & 64.0 & 40.6 & 84.7 & 35.5 & 84.2 & 56.6 & 65.4 & 20.2 & 75.4 & 30.5 & 58.3 \\
\quad +\,PACE & 89.6 & 49.7 & 77.8 & 37.1 & 75.1 & 35.9 & 88.2 & 42.7 & 92.1 & 67.9 & 88.8 & 58.4 & 84.4 & 46.9 & \textbf{70.1}\uivgain{11.8} \\
UI-Venus-7B & 74.0 & 22.8 & 61.1 & 14.7 & 57.9 & 25.0 & 77.1 & 31.8 & 75.7 & 39.6 & 53.3 & 25.8 & 66.6 & 24.7 & 50.6 \\
\quad +\,PACE & 77.3 & 30.3 & 68.7 & 25.9 & 65.0 & 29.7 & 81.9 & 35.5 & 85.9 & 49.1 & 73.8 & 36.0 & 74.9 & 32.6 & 58.8\uivgain{8.2} \\
UI-Venus-72B & 81.8 & 35.2 & 74.2 & 32.2 & 66.5 & 28.1 & 84.0 & 39.1 & 87.6 & 54.7 & 78.5 & 38.2 & 78.2 & 36.6 & 62.3 \\
\quad +\,PACE & 81.2 & 37.2 & 73.7 & 32.9 & 68.0 & 34.4 & 79.9 & 40.0 & 88.1 & 60.4 & 78.5 & 42.7 & 77.8 & 39.2 & 63.1\uivgain{0.8} \\
UI-TARS-1.5-7B & 60.4 & 16.6 & 63.1 & 13.3 & 39.1 & 14.1 & 65.3 & 21.8 & 72.3 & 35.8 & 45.8 & 20.2 & 57.9 & 18.7 & 42.9 \\
\quad +\,PACE & 73.4 & 20.0 & 66.7 & 21.7 & 48.7 & 15.6 & 75.7 & 22.7 & 83.1 & 39.6 & 68.2 & 34.8 & 68.6 & 24.3 & 51.7\uivgain{8.8} \\
GUI-G$^2$-7B & 70.1 & 25.5 & 59.6 & 18.9 & 57.9 & 23.4 & 75.0 & 27.3 & 76.8 & 43.4 & 53.3 & 21.3 & 65.6 & 25.0 & 50.1 \\
\quad +\,PACE & 77.9 & 37.2 & 66.2 & 25.9 & 73.6 & 28.1 & 81.9 & 26.4 & 86.4 & 56.6 & 72.0 & 39.3 & 76.2 & 33.6 & 59.9\uivgain{9.8} \\
InternVL3.5-8B & 38.3 & 5.5 & 23.7 & 4.9 & 15.2 & 4.7 & 48.6 & 12.7 & 33.3 & 13.2 & 22.4 & 3.4 & 29.6 & 7.0 & 20.9 \\
\quad +\,PACE & 67.5 & 20.7 & 56.6 & 14.0 & 39.1 & 17.2 & 68.8 & 23.6 & 72.9 & 35.8 & 57.9 & 21.3 & 59.7 & 20.7 & 44.8\uivgain{23.9} \\
InternVL3.5-14B & 43.5 & 9.7 & 33.8 & 4.2 & 21.3 & 6.2 & 57.6 & 19.1 & 51.4 & 13.2 & 33.6 & 3.4 & 39.5 & 9.1 & 27.9 \\
\quad +\,PACE & 70.1 & 22.8 & 63.1 & 13.3 & 53.8 & 25.0 & 75.7 & 27.3 & 75.1 & 37.7 & 60.7 & 20.2 & 66.1 & 22.5 & 49.5\uivgain{21.6} \\
InternVL3.5-38B & 59.1 & 11.0 & 40.4 & 11.9 & 19.8 & 14.1 & 61.1 & 24.5 & 55.9 & 20.8 & 50.5 & 9.0 & 46.2 & 14.6 & 34.1 \\
\quad +\,PACE & 70.1 & 24.8 & 65.2 & 25.2 & 42.1 & 20.3 & 73.6 & 28.2 & 76.8 & 41.5 & 66.4 & 31.5 & 64.8 & 27.5 & 50.5\uivgain{16.4} \\
\bottomrule
\end{tabular*}
\caption{Grounding accuracy (\%) on ScreenSpot-Pro. Each \emph{+\,PACE} row is paired with its backbone, and the arrow reports the change in overall accuracy. The best overall result is shown in \textbf{bold}.}
\label{tab:sspro}
\end{table*}

\subsection{Experimental Setup}

\paragraph{Benchmarks and evaluation metrics.}
We evaluate PACE on three complementary desktop GUI grounding benchmarks.
ScreenSpot-Pro~\citep{screenspot_pro} contains 1,581 samples from
high-resolution professional interfaces with small, densely packed targets,
directly testing fine-grained visual precision across six software domains.
UI-Vision~\citep{ui_vision} provides 5,479 Element Grounding samples from
diverse real-world applications and organizes instructions into Basic,
Functional, and Spatial settings, emphasizing both element appearance and
interface semantics. WinDeskGround~\citep{windeskground} evaluates robustness
in complex multi-window desktops with controlled occlusion, layout density,
and semantic interference; we report its challenging L3--L5 settings. We
report grounding accuracy, counting a prediction as correct when its click
lies inside the ground-truth box.

\paragraph{Backbone models.}
ScreenSpot-Pro and UI-Vision use twelve backbones ranging from 3B to 72B,
while WinDeskGround uses ten representative backbones. They include
general-purpose vision-language models from the
Qwen2.5-VL~\citep{qwen25_vl}, Qwen3-VL~\citep{qwen3_vl}, and
InternVL3.5~\citep{internvl35} families, as well as GUI-specialized models
including UI-Venus~\citep{ui_venus}, UI-TARS-1.5~\citep{ui_tars}, and
GUI-G$^2$~\citep{gui_g2}.

\paragraph{Implementation details.}
All experiments are conducted on NVIDIA H20 GPUs using vLLM inference in
bfloat16 precision with greedy decoding. We use OmniParser V2 as the UI
element detector $D$. By default, PACE constructs $K=5$ candidate regions
and selects the $K_g=3$ regions nearest to the coarse prediction as spatial
guideposts. The maximum observation depth is $L=3$, including the initial
full-screen view. The viewport shrink ratio is $\rho=0.5$, the minimum crop
size is $s_{\min}=768$ pixels, and the evidence-comparison crop size is
$s=384$ pixels. K-means uses a fixed seed of 42 to ensure reproducible region construction.

\paragraph{ScreenSpot-Pro.}
As shown in Table~\ref{tab:sspro}, PACE improves all twelve backbones, with an
average gain of 11.2 percentage points. The gains span model families and
parameter scales: general-purpose vision-language models and GUI-specialized
models improve by 13.4 and 6.9 points on average, respectively. The larger
gain on general-purpose models shows that PACE can substantially strengthen
their GUI grounding ability, while the consistent improvement on specialized
models indicates that it also complements their learned interface priors.
The gains extend to both text and icon targets, with average improvements of
12.4 and 9.3 points, respectively, showing consistent benefits across both
target types. Notably, PACE raises Qwen3-VL-32B from 58.3\% to 70.1\%, achieving the highest
overall accuracy among all backbone configurations reported in
Table~\ref{tab:sspro}.

\begin{table*}[!t]
\centering
\small
\setlength{\tabcolsep}{2.4pt}
\begin{tabular*}{\textwidth}{@{\extracolsep{\fill}}lcccclcccc@{}}
\toprule
\textbf{Model} & \textbf{Basic} & \textbf{Func.} & \textbf{Spatial} & \textbf{Avg}
& \textbf{Model} & \textbf{Basic} & \textbf{Func.} & \textbf{Spatial} & \textbf{Avg} \\
\midrule
GPT-4o & 1.6 & 1.5 & 1.0 & 1.4
& UGround-v1-7B & 15.4 & 17.1 & 6.3 & 12.9 \\
Claude-3.7-Sonnet & 9.5 & 7.7 & 7.6 & 8.3
& UI-TARS-7B & 20.1 & 24.3 & 8.4 & 17.6 \\
ShowUI-2B & 8.1 & 7.7 & 2.1 & 5.9
& UGround-v1-72B & 27.9 & 26.7 & 14.9 & 23.2 \\
OS-Atlas-7B & 12.2 & 11.2 & 3.7 & 9.0
& UI-TARS-72B & 31.4 & 30.5 & 14.7 & 25.5 \\
\midrule
Qwen2.5-VL-3B & 15.4 & 14.7 & 4.7 & 11.6
& UI-Venus-72B & 39.4 & 36.9 & 16.3 & 30.9 \\
\quad +\,PACE & 21.6 & 17.9 & 6.5 & 15.4\uivgain{3.8}
& \quad +\,PACE & 40.5 & 36.6 & 19.9 & 32.3\uivgain{1.4} \\
Qwen2.5-VL-7B & 19.6 & 17.8 & 8.8 & 15.4
& UI-TARS-1.5-7B & 25.6 & 26.5 & 10.0 & 20.7 \\
\quad +\,PACE & 26.2 & 24.8 & 10.1 & 20.4\uivgain{5.0}
& \quad +\,PACE & 26.4 & 26.0 & 11.5 & 21.3\uivgain{0.6} \\
Qwen2.5-VL-72B & 30.6 & 30.1 & 19.3 & 26.7
& GUI-G$^2$-7B & 34.8 & 33.4 & 11.5 & 26.6 \\
\quad +\,PACE & 36.7 & 34.5 & 19.2 & 30.1\uivgain{3.4}
& \quad +\,PACE & 36.6 & 35.3 & 14.0 & 28.6\uivgain{2.1} \\
Qwen3-VL-8B & 34.1 & 34.8 & 17.6 & 28.9
& InternVL3.5-8B & 21.1 & 19.4 & 9.3 & 16.6 \\
\quad +\,PACE & 40.1 & 39.1 & 20.4 & 33.2\uivgain{4.3}
& \quad +\,PACE & 25.8 & 25.5 & 13.2 & 21.5\uivgain{4.9} \\
Qwen3-VL-32B & 42.4 & 43.9 & 23.7 & 36.7
& InternVL3.5-14B & 27.7 & 26.2 & 11.2 & 21.7 \\
\quad +\,PACE & 46.0 & 44.1 & 27.6 & \textbf{39.3}\uivgain{2.6}
& \quad +\,PACE & 31.5 & 29.7 & 15.6 & 25.6\uivgain{3.9} \\
UI-Venus-7B & 35.6 & 31.8 & 11.5 & 26.3
& InternVL3.5-38B & 33.1 & 32.6 & 15.6 & 27.1 \\
\quad +\,PACE & 36.7 & 34.4 & 14.3 & 28.4\uivgain{2.1}
& \quad +\,PACE & 39.1 & 37.6 & 20.6 & 32.4\uivgain{5.3} \\
\bottomrule
\end{tabular*}
\caption{Element-grounding accuracy (\%) on UI-Vision. Selected official
baselines are reported above the midrule; paired backbone and PACE results are
arranged in two blocks below it. Arrows indicate the change in average
accuracy, and the best overall result is shown in \textbf{bold}.}
\label{tab:uivision}
\end{table*}

\paragraph{UI-Vision.}
Table~\ref{tab:uivision} further evaluates PACE across different instruction
types. PACE improves all twelve backbones, yielding an average gain of 3.3
percentage points. The average improvements on the Basic, Functional, and
Spatial settings are 4.0, 3.1, and 2.8 points, respectively. The larger gain on
Basic indicates that PACE effectively strengthens fine-grained element
localization. Its consistent gains on Functional and Spatial further show that
PACE remains effective when the target must be identified through its function
or its spatial relation to other elements. Notably, Qwen3-VL-32B achieves the
highest overall accuracy of 39.3\%, while InternVL3.5-38B obtains the largest
gain of 5.3 points. The larger gains on ScreenSpot-Pro are consistent with the
design goal of PACE: improving fine-grained perception and localization
reliability in dense, high-resolution interfaces.

\begin{table*}[t]
\centering
\small
\setlength{\tabcolsep}{2.2pt}
\begin{tabular*}{\textwidth}{@{\extracolsep{\fill}}lcccclcccc@{}}
\toprule
\textbf{Model} & \textbf{L3} & \textbf{L4} & \textbf{L5} & \textbf{Avg.}
& \textbf{Model} & \textbf{L3} & \textbf{L4} & \textbf{L5} & \textbf{Avg.}\\
\midrule
Qwen2.5-VL-7B & 57.52 & 30.46 & 12.24 & 33.41
& Qwen3-VL-8B & 72.10 & 41.20 & 16.40 & 43.23\\
\quad +\,PACE & 62.76 & 34.73 & 14.23
& 37.24\uivgain{3.83}
& \quad +\,PACE & 71.70 & 42.70 & 19.20
& 44.53\uivgain{1.30}\\
UI-Venus-7B & 71.98 & 42.40 & 17.33 & 43.90
& GUI-G$^2$-7B & 70.90 & 41.50 & 17.40 & 43.27\\
\quad +\,PACE & 74.93 & 44.62 & 19.91
& 46.49\uivgain{2.59}
& \quad +\,PACE & 72.60 & 44.90 & 17.90
& 45.13\uivgain{1.86}\\
Qwen3-VL-32B & 78.54 & 49.78 & 24.78
& \textbf{51.03}
& InternVL3.5-8B & 43.80 & 24.10 & 13.40 & 27.10\\
\quad +\,PACE & 78.10 & 50.00 & 23.67 & 50.59\uivdrop{0.44}
& \quad +\,PACE & 61.00 & 35.30 & 18.40
& 38.23\uivgain{11.13}\\
UI-TARS-1.5-7B & 39.50 & 20.40 & 11.00 & 23.63
& InternVL3.5-14B & 53.00 & 28.40 & 15.00 & 32.13\\
\quad +\,PACE & 61.58 & 32.12 & 15.10
& 36.27\uivgain{12.64}
& \quad +\,PACE & 57.10 & 33.30 & 16.70
& 35.70\uivgain{3.57}\\
Qwen2.5-VL-3B & 50.66 & 23.53 & 10.00 & 28.06
& InternVL3.5-38B & 58.70 & 33.30 & 17.20 & 36.40\\
\quad +\,PACE & 57.37 & 29.94 & 11.40
& 32.90\uivgain{4.84}
& \quad +\,PACE & 66.30 & 39.80 & 18.00
& 41.37\uivgain{4.97}\\
\bottomrule
\end{tabular*}
\caption{Grounding accuracy (\%) on the challenging L3--L5 settings of
WinDeskGround. Each indented \emph{+\,PACE} row is paired with the backbone
above it. Avg. is the mean over L3--L5. Arrows report the change in Avg.,
and the best overall Avg. is shown in \textbf{bold}.}
\label{tab:windeskground}
\end{table*}

\paragraph{WinDeskGround.}
Table~\ref{tab:windeskground} examines robustness in complex multi-window
environments. Across ten backbones, PACE improves L3, L4, and L5 by 6.67, 5.23,
and 1.98 percentage points on average, respectively, with positive gains in 27
of the 30 model--difficulty combinations. Notably, all ten backbones improve
on L4. Although the absolute gain becomes smaller on L5, the overall trend
remains positive, indicating that PACE retains positive benefits under
increasingly challenging visual conditions involving occlusion, visual
interference, and multi-window composition. Across the three benchmarks, gains
are largest when the target remains visible but is diluted by resolution,
clutter, or competing windows, as in ScreenSpot-Pro and WinDeskGround L3--L4,
but narrow on UI-Vision and WinDeskGround L5, where errors increasingly involve
functional or spatial reasoning or severe occlusion. This suggests that PACE is
most effective when relevant visual evidence remains available, but cannot
recover cues absent from every view.

\subsection{Comparison with Visual Test-Time Scaling Methods}

We further compare PACE with four representative training-free visual
test-time scaling methods on ScreenSpot-Pro, using Qwen2.5-VL-7B as the shared
backbone. To preserve method fidelity, all baselines follow their official
implementations, prompt templates, and inference procedures. As shown in
Table~\ref{tab:tts_comparison}, PACE achieves an overall accuracy of 45.5\%,
outperforming Direct by 15.7 percentage points. It also surpasses RegionFocus
and DiMo-GUI while requiring less computation. Compared with the more
lightweight UI-Zoomer, PACE improves accuracy by 7.1 points. PACE performs
within 0.8 points of AutoFocus while reducing the total GPU time from 16.52 to
10.08 GPU hours, a reduction of approximately 39\%. These results demonstrate a favorable trade-off between grounding accuracy
and test-time computation across diverse high-resolution GUI interfaces.

\begin{figure*}[t]
\centering
\includegraphics[width=0.94\textwidth]{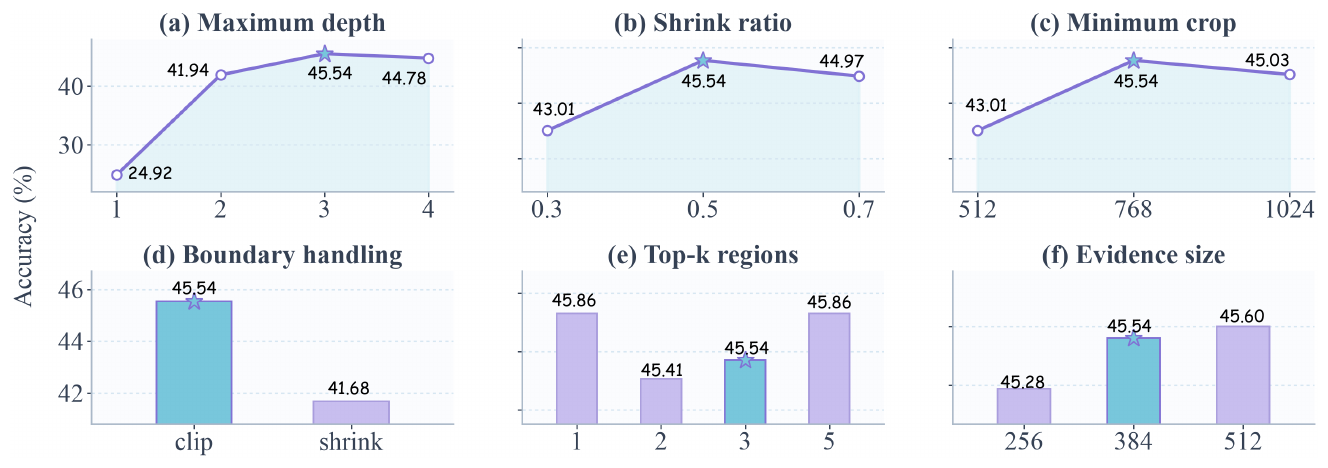}
\caption{Hyperparameter analysis on ScreenSpot-Pro with Qwen2.5-VL-7B.
A cyan star marks the default setting.}
\label{fig:hyperparameter}
\end{figure*}

\begin{table*}[!t]
\centering
\small
\setlength{\tabcolsep}{1.35pt}
\begin{tabular*}{\textwidth}{@{\extracolsep{\fill}}lcccccccccccccccc}
\toprule
\textbf{Method}
& \multicolumn{2}{c}{\textbf{Dev.}}
& \multicolumn{2}{c}{\textbf{Cre.}}
& \multicolumn{2}{c}{\textbf{CAD}}
& \multicolumn{2}{c}{\textbf{Sci.}}
& \multicolumn{2}{c}{\textbf{Off.}}
& \multicolumn{2}{c}{\textbf{OS}}
& \multicolumn{3}{c}{\textbf{Avg.}}
& \textbf{GPU$\cdot$h $\downarrow$}\\
\cmidrule(lr){2-3}\cmidrule(lr){4-5}\cmidrule(lr){6-7}
\cmidrule(lr){8-9}\cmidrule(lr){10-11}\cmidrule(lr){12-13}
\cmidrule(lr){14-16}
& text & icon & text & icon & text & icon & text & icon & text & icon
& text & icon & text & icon & avg & \\
\midrule
Direct & 51.3 & 8.3 & 36.4 & 6.3 & 25.9 & 6.2 & 51.4 & 11.8
& 55.4 & 20.8 & 37.4 & 9.0 & 42.4 & 9.4 & 29.8 & 5.60\\
UI-Zoomer & 66.2 & 10.3 & 47.5 & 14.0 & 42.1 & 9.4 & 50.0 & 11.8
& 62.1 & 28.3 & 53.3 & 22.5 & 53.0 & 14.7 & 38.4 & 6.16\\
RegionFocus & 56.5 & 5.5 & 43.9 & 5.6 & 33.0 & 1.6 & 54.9 & 10.0
& 59.9 & 22.6 & 39.3 & 16.9 & 47.7 & 9.1 & 33.0 & 13.58\\
DiMo-GUI & 29.9 & 7.6 & 29.8 & 8.4 & 17.3 & 6.2 & 47.2 & 11.8
& 42.9 & 22.6 & 30.8 & 7.9 & 32.3 & 9.8 & 23.7 & 12.04\\
AutoFocus & 67.5 & 13.1 & 57.1 & 17.6 & 50.8
& 11.1 & 72.2 & 18.5 & 78.5 & 32.7
& 55.1 & 24.7 & 63.4 & 18.4 & \textbf{46.3} & 16.52\\
PACE (Ours) & 70.1 & 20.7 & 53.0 & 15.4
& 45.7 & 12.5 & 61.1 & 16.4 & 75.1 & 32.1
& 65.4 & 34.8 & 60.8 & 20.9 & 45.5 & 10.08\\
\bottomrule
\end{tabular*}
\caption{ScreenSpot-Pro accuracy (\%) and full-benchmark GPU-hours with Qwen2.5-VL-7B.}
\label{tab:tts_comparison}
\end{table*}

\subsection{Ablation Studies}

\begin{center}
\centering
\small
\setlength{\tabcolsep}{2.0pt}
\begin{tabular*}{\columnwidth}{@{\extracolsep{\fill}}lcccc@{}}
\toprule
\textbf{Setting} & \textbf{Basic} & \textbf{Func.} & \textbf{Spatial}
& \textbf{Avg.} \\
\midrule
Direct & 42.40 & 43.90 & 23.70 & 36.67 \\
\quad +\,CG & 42.78 & 43.74 & 23.67 & 36.73 \\
Always-Update & 41.20 & 44.13 & 28.22 & 37.85 \\
\quad +\,CG & 42.61 & 44.02 & 28.17 & 38.26 \\
WSR & 41.82 & 44.53 & 27.96 & 38.10 \\
\quad +\,PACE & 46.00 & 44.10 & 27.60
& \textbf{39.30} \\
\bottomrule
\end{tabular*}
\captionof{table}{Ablation on UI-Vision with Qwen3-VL-32B. Each indented row
adds CG to the setting above; \emph{+\,PACE} combines CG with WSR. The best
overall Avg. is shown in \textbf{bold}.}
\label{tab:ablation}
\end{center}

We analyze CG and WSR on UI-Vision using Qwen3-VL-32B. As shown in
Table~\ref{tab:ablation}, CG alone changes accuracy only from 36.67\% to
36.73\%, but raises Always-Update from 37.85\% to 38.26\% and WSR from 38.10\%
to 39.30\%. CG therefore has limited value as a standalone modification, but provides a more useful initialization for subsequent local refinement and evidence-based click arbitration.

Keeping CG fixed, Always-Update reaches 38.26\%, showing that zoomed-in views
can yield useful candidate corrections. WSR uses the same candidate-generation
process but reaches 39.30\%, a further gain of 1.04 points. Candidate
generation and update validation therefore address distinct decisions:
proposing a new location and deciding whether it should replace the current
click. Across instruction types, the complete configuration improves Basic
and Spatial accuracy by 3.60 and 3.90 points, respectively, while leaving
Functional performance nearly unchanged. Its largest gains therefore arise in
element-level and spatial localization, where precise coordinate updates are
particularly important.

\paragraph{Hyperparameter sensitivity.}
Figure~\ref{fig:hyperparameter} shows a clear operating range for iterative
zooming. An observation depth of three performs best, whereas increasing it to
four slightly reduces performance; a more aggressive shrink ratio or a
512-pixel minimum crop also removes useful context. Preserving the requested
crop size near viewport boundaries outperforms shrinking the crop by 3.86
points, highlighting the importance of surrounding layout near screen edges.
Guidepost counts and evidence-crop sizes vary less, suggesting PACE is most
sensitive to balancing detail and context.

\section{Conclusion}

We introduced PACE, a training-free framework that preserves global context
and accepts a closer-view prediction only when stronger visual evidence
supports it. Across ScreenSpot-Pro, UI-Vision, and WinDeskGround, PACE improves
average accuracy by 11.2, 3.3, and 4.6 points across general-purpose and
GUI-specialized models. These results show that reliable visual scaling
requires both finer observations and evidence-based update control.

\section*{Acknowledgments}
This paper is partially supported by the National Natural Science Foundation of
China (No.~12227901), the Natural Science Foundation of China Youth Project
(No.~62402472), and the Natural Science Foundation of Jiangsu Province of China
Youth Project (No.~BK20250484). The AI-driven experiments, simulations and
model training were performed on the robotic AI-Scientist platform of Chinese
Academy of Sciences.

{\small
\bibliography{references}
}

\end{document}